\documentclass[wcp]{jmlr}

\usepackage[utf8]{inputenc} 
\usepackage[T1]{fontenc}    
\usepackage{hyperref}       
\usepackage{url}            
\usepackage{booktabs}       
\usepackage{amsfonts}       
\usepackage{nicefrac}       
\usepackage{microtype}      
\usepackage{xcolor}         

\usepackage{amsmath}
\usepackage{graphicx}
\usepackage{multirow}

\makeatletter
\let \@jmlrpages \@empty
\makeatother

\jmlrvolume{353,}
\jmlryear{2026}
\jmlrworkshop{ACML 2026 (to appear)}

\def\setspacing#1{\renewcommand{\baselinestretch}{#1}\small\normalsize}
\setspacing{1.00}
\usepackage{natbib}
\title[CMoE: Coarse-Grained Structured Sparsity in LLMs]{CMoE: Coarse-Grained
Structured Sparsity in \\ \vspace*{0.05in} LLMs for Efficient Compute and Data Movement}

\author{%
  \Name{Ga-Chun Lin}$^\dagger$ \Email{gachun.lin@mail.utoronto.ca} \\
  \Name{Toshiyuki Ichiba}$^\ddagger$ \Email{t.ichiba@fujitsu.com} \\
  \Name{Sameer Deshmukh}$^\ddagger$ \Email{deshmukh.sameer@fujitsu.com} \\
  \Name{Takumi Honda}$^\ddagger$ \Email{honda.takumi@fujitsu.com} \\
  \Name{Takahide Yoshikawa}$^\ddagger$ \Email{yoshikawa.takah@fujitsu.com} \\
  \Name{Tarek S. Abdelrahman}$^\dagger$ \Email{tsa@ece.utoronto.ca} \\
  ~\\
  \addr $^\dagger$University of Toronto, Canada ~\\
  \addr $^\ddagger$Fujitsu Limited, Japan
}

\editors{Andy Song, Bo Han and Sarah Erfani}

\begin{document}

\makeatletter
\let \@jmlrpages \@empty
\makeatother

\maketitle

\vspace*{-0.2in}
\begin{abstract}
We propose {\em Column-wise Mixture of Experts} (CMoE) to tackle the
problem of reducing compute and data movement costs of LLM inference
on multi-accelerator platforms. CMoE introduces coarse-grained structured
sparsity into attention and feedforward layers of an LLM, allowing
for efficient utilisation of high-speed data movement mechanisms used
to move data to/from accelerators' local memories.
CMoE partitions each weight matrix of a feedforward layer column-wise
across $E$ experts. A router activates $k$ out of these $E$ experts for
each input token, thereby reducing compute and weight data movement
by $\nicefrac{k}{E}$. CMoE similarly adds a router to a multi-head
attention layer, treating heads as experts, to achieve similar sparsity and
reductions in compute and data movement. CMoE further introduces a logit
biasing technique to encourage routers to repeat expert selections across
consecutive tokens, amplifying data movement savings beyond the sparsity-induced
baseline.  Empirical evaluation using 1B-parameter LLaMA~2 and Falcon, at 50\%
and 75\% sparsity levels, demonstrates the effectiveness of CMoE in realising
compute and data movement savings with modest impact on model perplexity.
These benefits and end-to-end inference-time speedups continue to be realised 
as model sizes vary from 250M to 13B parameters.
\end{abstract}

\section{Introduction}
\label{sec:intro}

Large Language Models (LLMs) have exponentially increased in size
over the past few years, now exceeding hundreds of billions of
parameters~\citep{dubey24llama3}. The resulting
increase in demand for compute and memory resources is prompting
the use of {\em multi-accelerator platforms} for both training
and inference of LLMs. Examples of such platforms include AMD's
Versal AI Engine~\citep{amdai}, Huawei's UB-Mesh~\citep{Ubmesh} and
Tenstorrent's AI servers~\citep{tenstorrent}.

Multi-accelerator platforms employ scalable arrays of
possibly heterogeneous accelerator engines to exploit
multiple levels of parallelism, including data, model, tensor, and expert
levels. Each engine has a small and fast local memory to store the engine's
working set of weights and activations. A high-speed data transfer mechanism,
such as direct memory access (DMA), moves data to and from this local memory.
Such data movement is a dominant cost
of LLM inference, with potentially repeated loading/unloading for each input
token~\citep{pope23efficiently}. Thus, reducing data movement
is central to efficient LLM deployment.

An effective approach to reducing compute and memory demands for LLM inference is
to introduce {\em sparsity} in the weights of a model (e.g.,~\citep{
frantar23sparsegpt, sun24wanda, mishra21sparse}).
Most of this work introduces unstructured or semi-structured sparsity, which
challenges high-speed transfer mechanisms optimised for large regular blocks of
data, limiting its effectiveness in reducing data movement on multi-accelerator
platforms.

In this paper, we propose and evaluate a novel approach that
introduces {\em coarse-grained structured} sparsity into LLMs, promoting
efficient data movement on multi-accelerator platforms.
The approach is based on Mixture-of-Experts (MoE) models and is applied to
both feedforward and attention layers. It divides the weight matrix
of a feedforward layer column-wise among $E$ experts, each a column
block of width $\nicefrac{d_{\mathrm{ff}}}{E}$, forming a separate
feedforward subnetwork. A router is trained to select a subset of $k$ out of
the $E$ experts for each token, effectively introducing coarse-grained
structured sparsity with a sparsity ratio $s = \nicefrac{(E-k)}{E}$.
A router is also trained to select a subset of $k$ out of $H$ heads in
each multi-head attention layer to achieve a similar sparsity of
$s = \nicefrac{(H-k)}{H}$. The {\em theoretical} reduction in compute and
data movement is proportional to $s$.

Our approach, referred to as {\em Column-wise Mixture of Experts} (CMoE),
is unique in several aspects. First, while CMoE utilises MoE, it differs from a
standard MoE in that it does not increase the model memory footprint. In a
standard MoE, each expert maintains its own fixed size weight matrix, growing
the total parameter count with $E$.
CMoE maintains total model size and {\em divides} the model among experts, each comprising
$\nicefrac{1}{E}$ of the columns of original weight matrices. Expert size
decreases as $E$ increases. Hence, activating subsets of experts reduces
both compute and data movement by the sparsity ratio.

Second, to the best of our knowledge, CMoE introduces a novel logit biasing
mechanism that adds a scalar bias to the router logits of {\em previously-active}
experts prior to top-$k$ selection, encouraging the router to repeat expert
selections across consecutive tokens. Unlike prior logit biasing for load
balancing~\citep{wang24loadbalance}, it exploits {\em temporal locality}: a reused
expert's weights need not be reloaded, improving data movement savings beyond
those from sparsity alone. The bias can be applied at inference time to any
trained CMoE model, or incorporated during training.

Finally, CMoE introduces {\em logical} sparsity: the full set of weights is
retained and the model activates a subset per token. Unlike contextual
sparsity~\citep{liu23dejavu, akhauri24shadowllm, mirzadeh24relu,
zhang22moefication}, which in feedforward layers selects individual neurons or
small irregular subsets of weights, CMoE selects coarse-grained column blocks suited to DMA-based data
movement; in attention layers, it selects heads as
in~\citet{jin24moh, shrestha25polarsparsity}, adding logit biasing for temporal
reuse. The router and experts are trained jointly end-to-end, which improves
quality at the cost of training time, unlike post-training
methods~\citep{frantar23sparsegpt, sun24wanda}.

We evaluate CMoE on 1B-parameter LLaMA~2 and Falcon trained on a 250M-token
subset of C4, sweeping $E \in \{4, \ldots, 64\}$ at 50\% and 75\% sparsity. \textcolor{black}{At
50\% sparsity with inference-time logit biasing, CMoE achieves a $2\times$
theoretical reduction in compute and about $4\times$ in data movement on LLaMA~2,
with perplexity essentially equivalent to that of the dense baseline at
$E \geq 32$, and similar results for Falcon.} At 75\% sparsity these savings rise to $4\times$ and about
$4.5\times$, at a higher perplexity penalty. Attention layers prove far less
sensitive to sparsification than feedforward layers, so non-uniform sparsity
attains high effective sparsity at modest penalties. These trends hold for model
sizes from 250M to 13B, and proof-of-concept experiments on a GPU server show that
the savings translate to end-to-end speedups.

Thus, the contributions of this work are as follows:
\vspace*{-0.05in}
\begin{enumerate}
    \item An MoE-based approach that introduces coarse-grained
          structured sparsity in LLMs, leading to compute and
          data movement savings on multi-accelerator platforms,
          with modest impact on model performance.
          \vspace*{-0.05in}

    \item A novel logit biasing mechanism that increases temporal locality
          in expert selection relative to an unbiased router, further
          increasing data movement savings.
          \vspace*{-0.05in}

    \item An empirical evaluation that demonstrates the viability
          of CMoE to relatively large sparsity ratios across model
          architectures and sizes.
\end{enumerate}


\section{Background}
\label{sec:background}


{\bf Mixture-of-Experts} (MoE) architectures conditionally activate a subset of
parameters per input token, enabling models to scale parameter count without
proportionally scaling compute~\citep{shazeer17moe}. Scalable training of sparse
MoE LLMs was demonstrated by \citet{fedus22switch}, and subsequent work has
scaled MoE LLMs further~\citep{du22glam, jiang24mixtral} and refined routing and
load balancing~\citep{zhou22expertchoice, zhong24lory, wang24loadbalance}. In
standard MoE, each expert has its own full weight matrix, so total parameter
count scales with $O(E)$ and data movement per token remains proportional to the
size of the active experts' full matrices.


{\bf Multi-Head Attention} (MHA)~\citep{vaswani17attention},
decomposes attention computations into $H$ parallel heads, each projecting
the input into an independent $d_{\mathrm{head}} = d_{\mathrm{model}} / H$
dimensional subspace and computing attention separately. The outputs are
concatenated and projected back to the model dimension. Each head is a
self-contained module with its own projection matrices. Prior work 
established that heads can be selectively suppressed or removed with
limited accuracy impact~\citep{michel19sixteen, voita19heads}.


{\bf Target Multi-Accelerator Platform}. We target a platform with  
$k$ accelerators and exploit \emph{expert parallelism}~\citep{fedus22switch}
in which each accelerator is responsible for one active
expert at a time. Each accelerator has on-device memory (e.g., SRAM) 
backed by high-bandwidth memory (HBM). Weights
are transferred from/to HBM to/from each accelerator using direct memory access 
(DMA), which efficiently moves regular blocks of weight data. Weights that 
remain selected across consecutive
tokens can be retained in on-accelerator memory without reloading, whereas weights
of newly selected experts must be re-fetched from HBM. 
On-chip memory bandwidth exceeds HBM-accelerator bandwidth by about an
order of magnitude~\citep{dao22flashattention}.

\section{The CMoE Approach}
\label{sec:cmoe}

\textcolor{black}{CMoE partitions each attention and feedforward layer among $E$ experts, of
which $k$ are activated per token, reducing compute and weight data movement to a
fraction $\nicefrac{k}{E}$ without changing the parameter count. Experts are
attention heads (Section~\ref{sec:cmoe:attention}) or contiguous column blocks of
a feedforward weight matrix (Section~\ref{sec:cmoe:ff}); in both cases, a logit
bias (Section~\ref{sec:cmoe:reuse}) encourages expert reuse across tokens to
further reduce data movement.}

\subsection{Preliminaries}
\label{sec:cmoe:prelim}

\paragraph{Multi-head attention.}
Token representations are row vectors. Let $X \in \mathbb{R}^{L \times d}$
denote a sequence of $L$ token representations, where $d$ is the model
dimension. Standard multi-head attention (MHA) with $H$ heads computes, for
each head $h \in \{1, \ldots, H\}$,
\begin{equation}
    \text{head}_h = \text{Attn}\!\left(X W^Q_h,\; X W^K_h,\; X W^V_h\right),
\end{equation}
where $W^Q_h, W^K_h, W^V_h \in \mathbb{R}^{d \times d_h}$ are per-head
projection matrices, $d_h = \nicefrac{d}{H}$ is the per-head dimension, and
$\text{Attn}$ denotes scaled dot-product attention. The outputs of all heads
are concatenated and projected by $W^O \in \mathbb{R}^{d \times d}$.
Partitioning $W^O$ row-wise into $H$ blocks $W^O_h \in \mathbb{R}^{d_h \times d}$,
this is equivalently a sum of per-head terms:
\begin{equation}
    \text{MHA}(X) = \left[\text{head}_1 \;\cdots\; \text{head}_H\right] W^O
                  = \sum_{h=1}^{H} \text{head}_h\, W^O_h.
    \label{eq:mha}
\end{equation}

\paragraph{Feedforward layer.}
Let $x \in \mathbb{R}^{1 \times d}$ denote a single token representation.
LLaMA~2 uses the gated SwiGLU feedforward layer~\citep{shazeer20glu}:
\begin{equation}
    \text{FFN}(x) = \left[\text{SiLU}\!\left(x W_{\text{gate}}\right) \odot
                    \left(x W_{\text{up}}\right)\right] W_{\text{down}},
    \label{eq:ffn}
\end{equation}
where $W_{\text{gate}}, W_{\text{up}} \in \mathbb{R}^{d \times d_{\text{ff}}}$,
$W_{\text{down}} \in \mathbb{R}^{d_{\text{ff}} \times d}$, and $d_{\text{ff}}$
is the feedforward hidden dimension. Falcon uses the two-matrix form
$\sigma(x W_{\text{up}})\, W_{\text{down}}$ with a pointwise activation
$\sigma$; everything below applies to it with the gate omitted.

\subsection{CMoE for Attention Layers}
\label{sec:cmoe:attention}

\paragraph{Heads as experts.}
Each head (Equation~\ref{eq:mha}) is an independent computational unit of equal
size, directly analogous to a CMoE expert, and prior work has established that not
all heads are necessary for every input~\citep{michel19sixteen, voita19heads}.
\textcolor{black}{We therefore apply the CMoE routing mechanism directly over heads,
treating each head as an expert.}

\paragraph{Formulation.}
Routing is per token. For the token representation $x$ at a given position, a
router produces logits $g = x W_r \in \mathbb{R}^{1 \times H}$ over the $H$
heads, where $W_r \in \mathbb{R}^{d \times H}$, and the top-$k$ heads are
selected to form the active set $\mathcal{S} \subseteq \{1, \ldots, H\}$ with
$|\mathcal{S}| = k$. Combine weights are obtained by applying softmax over the
selected logits:
\begin{equation}
    \pi_i = \frac{\exp(g_i)}{\sum_{j \in \mathcal{S}} \exp(g_j)},
    \quad i \in \mathcal{S}.
    \label{eq:combine}
\end{equation}
Using the block form of Equation~\ref{eq:mha}, the CMoE-MHA output at that
position is
\begin{equation}
    \text{CMoE-MHA}(x) = \sum_{i \in \mathcal{S}} \pi_i \cdot \text{head}_i\, W^O_i,
    \label{eq:cmoe-mha}
\end{equation}
where $\text{head}_i \in \mathbb{R}^{1 \times d_h}$ is the output of head $i$
at that position, attending over its cached history
(Section~\ref{sec:cmoe:kv}). Each head together with its own output block is an
additively separable term, so omitting a head is well defined, and the model is
trained end-to-end with routing in place. For an inactive head, the query, key,
and value projections, the attention operation, and the matching block $W^O_i$
are all skipped, so compute and weight data movement fall to a fraction
$\nicefrac{k}{H}$ of full MHA. A logit bias (Section~\ref{sec:cmoe:reuse}) is
applied over head indices in place of expert indices, with the same
inference-time and training-time variants.

\paragraph{Compute and data movement savings.}
The logit bias of Section~\ref{sec:cmoe:reuse} further reduces data movement
below the $\nicefrac{k}{H}$ fraction by encouraging the same heads to be reused
across tokens. Because each retained head still attends over a history spanning
the full range of the sequence, thinned to the positions at which the head was
active (Section~\ref{sec:cmoe:kv}), suppressing heads typically has a small
quality impact, as shown empirically in Section~\ref{sec:eval}.

\subsubsection{Interaction with the KV cache}
\label{sec:cmoe:kv}

Under CMoE, only the $k$ routed heads execute at a given token position. An
inactive head computes none of $Q$, $K$, or $V$, and thus neither reads from nor
appends to the KV cache. Head $i$'s cache therefore accumulates only the positions
at which the head was active: its history \emph{still spans the full range of the
sequence}, but is thinned. When head $i$ is selected again, it attends over this
thinned history; no key or value state is reconstructed for skipped positions. No
position is lost to the layer, since exactly $k$ heads write a cache entry at every
position.

\textcolor{black}{The differing history lengths are absorbed within each head: softmax
normalises over however many positions it holds, and its output is $1 \times d_h$
regardless. Since the model is trained with routing in place, its weights are fit
to these semantics, and every perplexity we report, measured against a dense
baseline with full histories, already reflects the cost of the thinned histories.}
Attending over an incomplete history is common in the literature, and we
make no claim to it: sliding-window attention, attention
sinks~\citep{xiao24sinks}, and KV-eviction methods~\citep{zhang23h2o} discard
entries and never reconstruct them, and natively trainable sparse
attention~\citep{yuan25nsa}, like CMoE, trains the model to attend sparsely rather
than imposing sparsity after training.

The reported compute and data movement reductions are unaffected, since nothing is
recomputed for missing entries. Moreover, with a layout that stores only the
entries written, the cache itself shrinks. If head $i$ is
active at a fraction $p_i$ of positions, with $\sum_i p_i = k$, the cache stores a
fraction $\nicefrac{k}{H}$ of the dense entries, and a decoding step, in which only
the $k$ active heads read their histories, reads a fraction
$\nicefrac{1}{H}\sum_i p_i^2$, which is $(\nicefrac{k}{H})^2$ for a balanced router.
The KV cache is thus not a source of additional data movement under CMoE.

\subsection{CMoE for Feedforward Layers}
\label{sec:cmoe:ff}

\paragraph{Formulation.}
CMoE introduces structured sparsity into the feedforward layer by partitioning
its hidden channels across $E$ experts. Concretely, the gate and up-projection
matrices are partitioned into $E$ contiguous column blocks of equal width,
\begin{equation}
    W_{\text{up}} = \left[W^{(1)}_{\text{up}} \;\Big|\; \cdots \;\Big|\; W^{(E)}_{\text{up}}\right],
    \qquad W^{(i)}_{\text{up}} \in \mathbb{R}^{d \times \nicefrac{d_{\text{ff}}}{E}},
\end{equation}
and likewise for $W_{\text{gate}}$, and the down-projection matrix
$W_{\text{down}}$ is partitioned row-wise over the same range of hidden
channels, $W^{(i)}_{\text{down}} \in \mathbb{R}^{\nicefrac{d_{\text{ff}}}{E} \times d}$.
Expert $i$ is the triple
$\left(W^{(i)}_{\text{gate}}, W^{(i)}_{\text{up}}, W^{(i)}_{\text{down}}\right)$,
which computes
\begin{equation}
    f_i(x) = \left[\text{SiLU}\!\left(x W^{(i)}_{\text{gate}}\right) \odot
             \left(x W^{(i)}_{\text{up}}\right)\right] W^{(i)}_{\text{down}}.
    \label{eq:ffn-expert}
\end{equation}
The dense layer is exactly the sum of its $E$ experts. No weights are duplicated
or discarded, so the total parameter count is unchanged.

\paragraph{Routing and sparse computation.}
A router maps the token representation $x$ to logits
$g = x W_r \in \mathbb{R}^{1 \times E}$, where $W_r \in \mathbb{R}^{d \times E}$
is a learned linear projection. The top-$k$ experts by logit value form the
active set $\mathcal{S} \subseteq \{1, \ldots, E\}$ with $|\mathcal{S}| = k$,
and the combine weights $\pi_i$ are computed as in Equation~\ref{eq:combine}.
The CMoE feedforward output is then a weighted sum over the active experts:
\begin{equation}
    \text{CMoE-FFN}(x) = \sum_{i \in \mathcal{S}} \pi_i \cdot f_i(x).
    \label{eq:cmoe-ffn}
\end{equation}

\paragraph{Compute and data movement savings.}
As in attention layers, evaluating only $k$ of $E$ column blocks reduces
compute and weight data movement to a fraction $\nicefrac{k}{E}$
(Equations~\ref{eq:ffn} and~\ref{eq:cmoe-ffn}). Unlike attention, however,
restricting computation to a subset of the weight matrix reduces the layer's
effective capacity per token and may increase perplexity relative to the dense
baseline; the degree depends on the sparsity level and the number of experts, as
characterised empirically in Section~\ref{sec:eval}.

\subsection{Biasing Logits to Induce Expert Reuse}
\label{sec:cmoe:reuse}

\textcolor{black}{The logit bias applies equally to attention
(Section~\ref{sec:cmoe:attention}) and feedforward layers
(Section~\ref{sec:cmoe:ff}), before top-$k$ selection in both. \textbf{\em We use
the term ``expert'' for either an attention head or a feedforward column block.}}

\paragraph{Motivation.}
\textcolor{black}{Sparsity alone reduces weight loads by at most $\nicefrac{E}{k}$.
Further savings come from {\em temporal reuse}: since each of the $k$ accelerators
holds one active expert (Section~\ref{sec:background}), an expert selected for two
consecutive tokens is already resident and need not be reloaded, whereas a newly
selected expert must be loaded in place of a deselected one.}

We define the \emph{reuse speedup} as the ratio of
weight loads incurred without reuse to those incurred with reuse, where a load
occurs for expert $i$ at token position $t$ if and only if expert $i$ was not
among the $k$ selected experts at position $t - 1$. The reuse speedup is bounded
above by $T$, the number of tokens processed in sequence, in the limit of perfect
temporal locality (the same $k$ experts selected for every token, so each expert is
loaded once over the whole sequence), and equals 1 when consecutive
selections share no experts.

The degree of reuse depends on the empirical overlap between consecutive
selections. For fixed $E$, smaller values of $k$ reduce the probability of
random overlap, making an explicit reuse mechanism more valuable at higher
sparsity levels. \textcolor{black}{Without any intervention, the router has no incentive to
produce temporally consistent selections, though a trained router may still
exhibit a modest degree of \emph{natural} reuse.}

\paragraph{Logit bias mechanism.}
We introduce a reuse-inducing mechanism, based on the insight that, at
token $t$, an expert may be selected for a small positive logit while a
previously used expert is dropped for a small negative one. Thus, prior to top-$k$ selection at token $t$, a fixed
scalar bias $\alpha > 0$ is added to the router logits
corresponding to the experts selected at the preceding token $t - 1$ to
increase the logit value of the previously selected experts:
\begin{equation}
    \tilde{g}^{(t)}_i = g^{(t)}_i + \alpha \cdot \mathbf{1}\!\left[i \in \mathcal{S}^{(t-1)}\right],
    \label{eq:logit-bias}
\end{equation}
where $g^{(t)} = x^{(t)} W_r$ are the raw router logits at position $t$,
$\mathcal{S}^{(t-1)}$ is the active set at the preceding position, and
$\mathbf{1}[\cdot]$ is the indicator function. Top-$k$ selection is then
applied to $\tilde{g}^{(t)}$ rather than $g^{(t)}$. The bias $\alpha$ is a
fixed scalar hyperparameter whose effect is to increase the probability that
previously-active experts are selected again. The combine weights $\pi_i$
(Equation~\ref{eq:combine}) are still computed from the raw logits $g^{(t)}$,
so the bias changes only which experts are selected, not how much each
selected expert contributes.

To illustrate, consider $E = 4$ and $k = 2$. Suppose experts $\{2, 4\}$ are
selected at token $t-1$. At the next token $t$, the raw logits
$g^{(t)} = [1.48, -0.10, 0.13, -2.00]$ would select $\{1, 3\}$, sharing no expert
with $t-1$ and so requiring two fresh weight loads. Adding $\alpha = 1.0$ to the
experts selected at $t-1$ (here $\{2, 4\}$) raises expert 2's logit from $-0.10$ to
$0.90$, now above expert 3's $0.13$. The active set at $t$ becomes $\{1, 2\}$,
reusing expert 2 from $t-1$ with no change to the model weights.

\paragraph{Inference-time and training-time variants.}
We consider two variants of logit bias. In the \textit{inference-time}
variant, the bias is applied only at inference and the underlying model
parameters are not modified. This requires no retraining and can be applied
to any CMoE model post hoc, at the cost of a potential increase in perplexity
since the model was not trained to accommodate the modified routing. In the
\textit{training-time} variant, the bias is applied during training as well,
allowing the model to adapt to the modified routing distribution and partially
compensate for the constraint it imposes.

\section{Evaluation}
\label{sec:eval}

We evaluate CMoE for two LLMs representative of mainstream open-source
architectures: 1B-parameter \textbf{LLaMA~2}~\citep{touvron23llama2} and
\textbf{Falcon}~\citep{almazrouei23falcon}. Falcon uses parallel attention and
feedforward sublayers, in contrast to the serial arrangement in LLaMA~2. Although
small by production standards, 1B parameters balance evaluation cost against
representativeness of the trends we characterise, and we assess a subset of
configurations on models from 250M to 13B parameters.

We apply CMoE in three variants: {\bf CMoE-N}, with no logit bias, so that any
overlap between consecutive expert selections is the router's own (\emph{natural}
reuse); {\bf CMoE-I}, with inference-time logit bias; and {\bf CMoE-T}, with
training-time logit bias. They are compared to {\bf Mono}, the unmodified dense
model, which loads all weights for every token and is the reference for both
quality and data movement.

\textcolor{black}{CMoE-N serves two purposes. First, it isolates the contribution of the reuse
mechanism: CMoE-I and CMoE-T differ from CMoE-N only in the logit bias, under
identical architecture, data, budget, and seed. Second, it is the closest
counterpart to existing work that keeps this comparison fair: without the bias,
CMoE reduces to a partition of feedforward neurons into experts and MoE-style head
routing, each with precedent~\citep{zhang22moefication, jin24moh} that
we make no claim to improve upon. Although the two differ in their details, CMoE-N
thus serves as a proxy for MoH~\citep{jin24moh}, and our comparisons against it
demonstrate the value of the logit bias.}

All models are trained on a 250M-token subset of C4~\citep{raffel20t5}
(Appendix~\ref{sec:datasets}\footnote{All appendices referenced in the paper appear
in the associated Supplementary Material.}) with a single fixed seed. 
This is below the
compute-optimal budget~\citep{hoffmann22chinchilla}, which even at 1B would take
about a month per run on our hardware, a constraint common in research without
industry-scale compute~\citep{khandelwal25academic, besiroglu24computedivide}. Our
experiments therefore compare configurations under controlled conditions, each
seeing the same data in the same order and schedule, rather than establish
absolute quality. Absolute perplexities, and small differences from Mono in
particular, are subject to the budget and single seed; the data movement speedups,
which derive from routing behaviour, are less sensitive
(Appendix~\ref{sec:budget}).

\textcolor{black}{We use three metrics: {\em perplexity} on the C4 validation split, and the
theoretical {\em compute} and {\em data movement speedups}, which follow from the
sparsity level and, for the latter, from expert reuse within a one-token window
(Section~\ref{sec:cmoe:reuse}).}

We use the same sparsity level, and the same number of experts in feedforward
layers as heads in attention layers, so {\em $E$ denotes both unless otherwise
stated}. The logit bias is $\alpha = 0.05$ for attention and 0.2 for feedforward
layers; its selection, training details, and the natural-versus-induced reuse
decomposition are in Appendices~\ref{sec:hardware} and~\ref{sec:ablation}.

Our evaluation aims to answer the following research questions:
\vspace*{-0.05in}
\begin{itemize}
\item {\bf RQ1}. How effective is CMoE in maintaining model performance?
\vspace*{-0.05in}
\item {\bf RQ2}. How does CMoE affect attention and feedforward layers?
\vspace*{-0.05in}
\item {\bf RQ3}. What are the achievable compute and data
movement savings?
\vspace*{-0.05in}
\item {\bf RQ4}. Are there viable tradeoffs between sparsity
level and model performance?
\vspace*{-0.05in}
\item {\bf RQ5}. Does the effectiveness of CMoE hold as model size
scales?
\end{itemize}

\subsection{CMoE Applied to Attention and Feedforward Layers}
\label{sec:eval:combined}

\begin{figure}[h]
    \centering
    \begin{minipage}[t]{0.46\linewidth}
        \includegraphics[width=\linewidth]{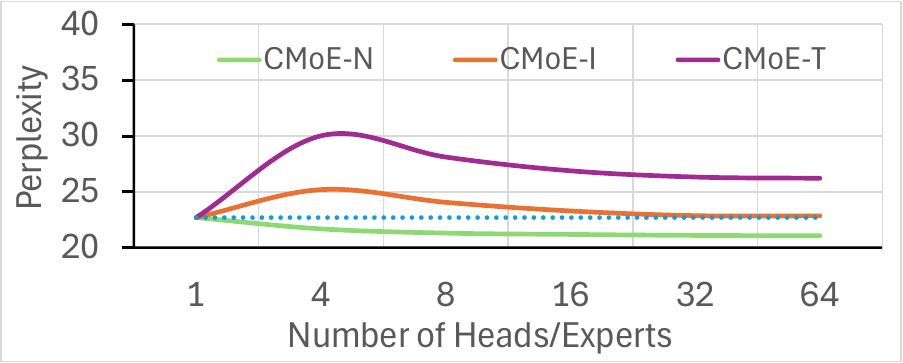}
        \centerline{(a) LLaMA~2 1B, 50\% sparsity.}
    \end{minipage}
\hfill
    \begin{minipage}[t]{0.46\linewidth}
        \includegraphics[width=\linewidth]{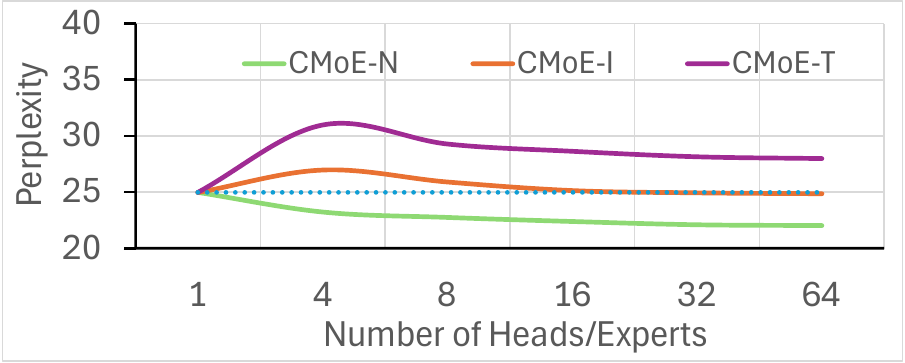}
        \centerline{(b) Falcon 1B, 50\% sparsity.}
    \end{minipage}
    \\[0.3em]
    \begin{minipage}[t]{0.46\linewidth}
        \includegraphics[width=\linewidth]{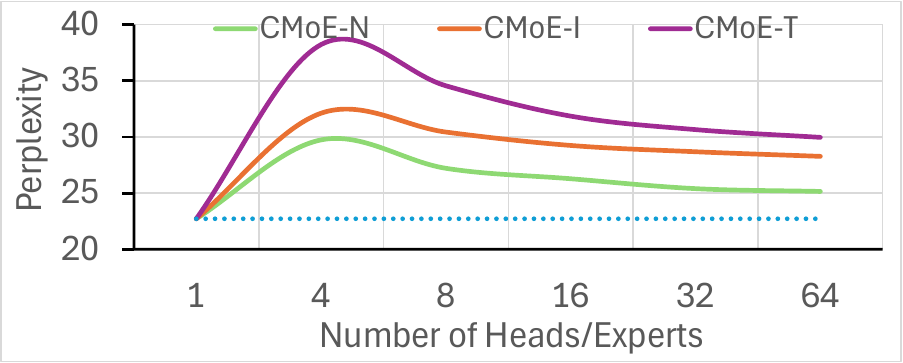}
        \centerline{(c) LLaMA~2 1B, 75\% sparsity.}
    \end{minipage}
    \hfill
    \begin{minipage}[t]{0.46\linewidth}
        \includegraphics[width=\linewidth]{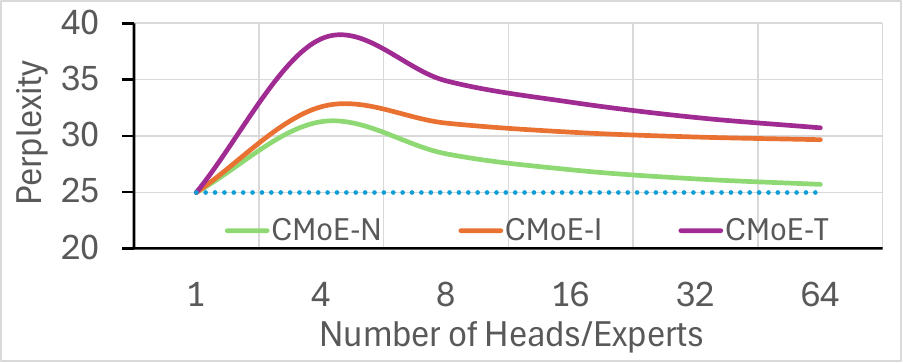}
        \centerline{(d) Falcon 1B, 75\% sparsity.}
    \end{minipage}
    \vspace*{-0.05in}
    \caption{Perplexity vs.\ $E$ for CMoE applied to both feedforward and attention layers.}
    \label{fig:combined}
\end{figure}

Figure~\ref{fig:combined} shows the perplexity of the three variants for
$E \in \{4, 8, 16, 32, 64\}$ at 50\% and 75\% sparsity ($k = \nicefrac{E}{2}$ and
$\nicefrac{E}{4}$), targeting both layer types, with the Mono baseline ($E=1$,
$H=32$) as a horizontal line. Several conclusions follow.

First, after an initial increase at $E = 4$, perplexity decreases monotonically
with $E$ for both models, all variants, and both sparsity levels, with diminishing
returns past $E = 32$. The increase at $E = 4$ suggests the partition is too coarse
there for the router to learn meaningful specialisation. For CMoE-N at $E = 32$ or
$64$, perplexity is slightly below Mono at 50\% sparsity, which given our budget
and single seed we read as parity, and no more than 12\% above at 75\%. This
validates our fixed-size approach of dividing the model among experts ({\bf RQ1}).

Second, CMoE-I and CMoE-T incur a perplexity penalty relative to CMoE-N, as
expected since favouring previously-selected experts reduces routing flexibility.
At $E = 64$, the increase over Mono is at most 16\% at 50\% sparsity but up to 32\%
at 75\%, indicating a practical sparsity ceiling of 75\%.

Third, CMoE-I consistently incurs a smaller penalty than CMoE-T, counterintuitively.
We attribute this to the training-time bias concentrating selection on a few
frequently reused experts that receive disproportionate gradient signal, leaving
others undertrained; the inference-time bias instead nudges a model trained without
this imbalance. All of these trends hold across both LLaMA~2 and Falcon,
suggesting they are not an artifact of one architecture.

\begin{table}[h]
    \centering
    \caption{Theoretical data movement speedups for CMoE.}
    \label{tab:combined-speedup}
        \setlength{\tabcolsep}{3pt}
    \resizebox{\textwidth}{!}{%
    \begin{tabular}{lcccc|cccc|cccc}
        \toprule
        & \multicolumn{4}{c|}{\textbf{Natural (CMoE-N)}}
        & \multicolumn{4}{c|}{\textbf{Inference-Time (CMoE-I)}}
        & \multicolumn{4}{c}{\textbf{Training-Time (CMoE-T)}} \\
        \cmidrule(lr){2-5} \cmidrule(lr){6-9} \cmidrule(lr){10-13}
        & \multicolumn{2}{c}{\textbf{LLaMA~2}} & \multicolumn{2}{c|}{\textbf{Falcon}}
        & \multicolumn{2}{c}{\textbf{LLaMA~2}} & \multicolumn{2}{c|}{\textbf{Falcon}}
        & \multicolumn{2}{c}{\textbf{LLaMA~2}} & \multicolumn{2}{c}{\textbf{Falcon}} \\
        \cmidrule(lr){2-3} \cmidrule(lr){4-5} \cmidrule(lr){6-7}
        \cmidrule(lr){8-9} \cmidrule(lr){10-11} \cmidrule(lr){12-13}
        \textbf{E/H}
        & \textbf{50\%} & \textbf{75\%} & \textbf{50\%} & \textbf{75\%}
        & \textbf{50\%} & \textbf{75\%} & \textbf{50\%} & \textbf{75\%}
        & \textbf{50\%} & \textbf{75\%} & \textbf{50\%} & \textbf{75\%} \\
        \midrule
        4  & 2.21 & 4.04 & 2.15 & 4.04
           & 2.50 & 4.08 & 2.35 & 4.08 & 2.57 & 4.20 & 2.35 & 4.24 \\
        8  & 2.36 & 4.11 & 2.31 & 4.07
           & 2.92 & 4.23 & 2.77 & 4.15 & 3.04 & 4.44 & 2.88 & 4.44 \\
        16 & 2.53 & 4.18 & 2.39 & 4.14
           & 3.54 & 4.38 & 3.04 & 4.31 & 3.77 & 4.64 & 3.45 & 4.76 \\
        32 & 2.58 & 4.21 & 2.52 & 4.18
           & 3.77 & 4.46 & 3.50 & 4.38 & 4.21 & 4.88 & 4.03 & 4.97 \\
        64 & 2.62 & 4.24 & 2.59 & 4.21
           & 3.96 & 4.54 & 3.81 & 4.46 & 4.62 & 5.05 & 4.43 & 5.13 \\
        \bottomrule
    \end{tabular}%
    }

\end{table}

Table~\ref{tab:combined-speedup} gives the theoretical data movement speedups.
The compute speedup is $2\times$ at 50\% and $4\times$ at 75\% sparsity by
construction. The data movement speedup combines this sparsity factor
$\nicefrac{E}{k}$ with a reuse factor $\nicefrac{1}{(1-r)}$, where $r$ is the
fraction of the $k$ experts active at a token that were also active at the
preceding one (Appendix~\ref{sec:ablation:natural}). Since any overlap, including
chance overlap, raises this factor above one, we compare the variants, which
differ only in the bias, rather than treat $\nicefrac{E}{k}$ as a baseline. At
$E = 64$ and 50\% sparsity, CMoE-I reaches $3.96\times$ for LLaMA~2 against
$2.62\times$ for CMoE-N, and at 75\% sparsity speedups reach $5.13\times$
(Falcon, CMoE-T). CMoE-I and CMoE-T exceed CMoE-N in every configuration,
confirming that the logit bias consistently adds reuse on top of the unbiased
router ({\bf RQ2} and {\bf RQ3}).

\subsection{CMoE Applied to Attention Layers Only}
\label{sec:eval:attn}

\begin{figure}[h]
    \centering
    \begin{minipage}[t]{0.46\linewidth}
        \includegraphics[width=\linewidth]{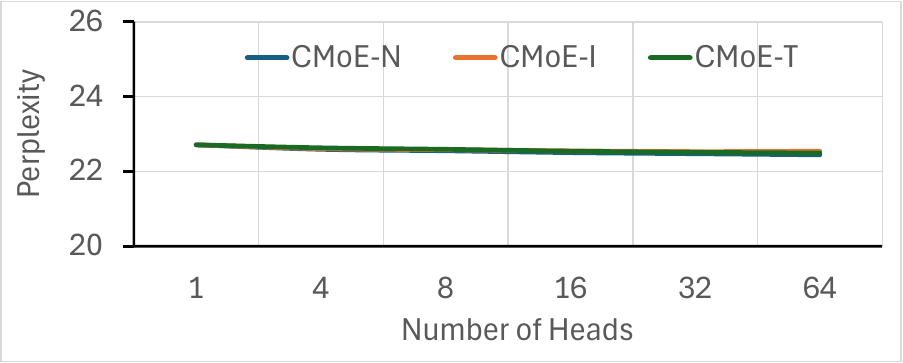}
        \centerline{(a) LLaMA~2 1B, 50\% sparsity.}
    \end{minipage}
\hfill
    \begin{minipage}[t]{0.46\linewidth}
        \includegraphics[width=\linewidth]{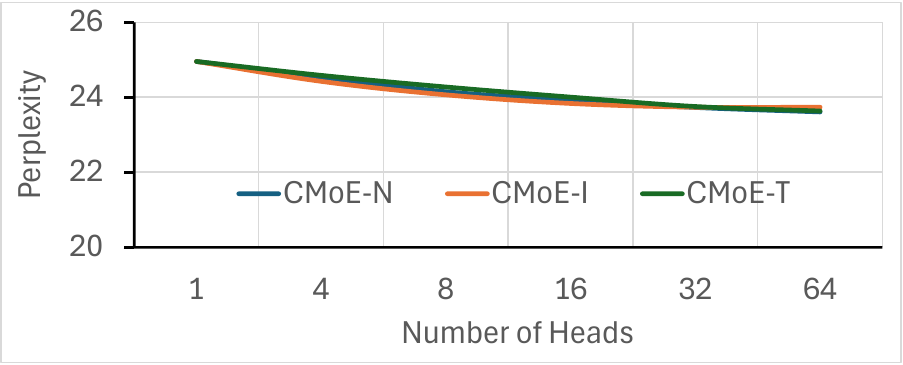}
        \centerline{(b) Falcon 1B, 50\% sparsity.}
    \end{minipage}
    \\[0.3em]
    \begin{minipage}[t]{0.46\linewidth}
        \includegraphics[width=\linewidth]{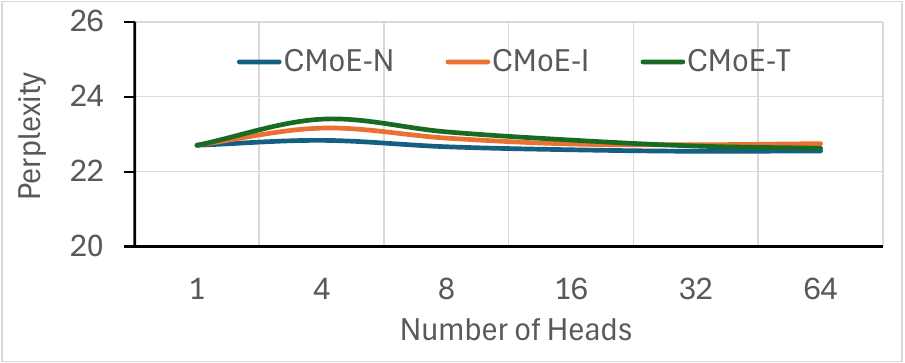}
        \centerline{(c) LLaMA~2 1B, 75\% sparsity.}
    \end{minipage}
    \hfill
    \begin{minipage}[t]{0.46\linewidth}
        \includegraphics[width=\linewidth]{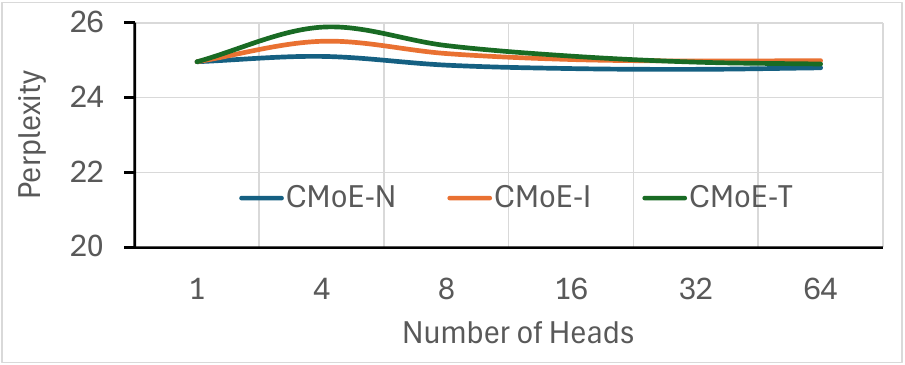}
        \centerline{(d) Falcon 1B, 75\% sparsity.}
    \end{minipage}
    \vspace*{-0.05in}
    \caption{Perplexity vs.\ $H$ for CMoE applied to attention layers only.}
    \label{fig:attn}
\end{figure}

Figure~\ref{fig:attn} repeats this sweep with CMoE applied to attention layers
only. The trends recur, but attention is markedly less sensitive to
sparsification: relative to CMoE-N at $H=32$, perplexity ranges from $-5\%$ to
$+4\%$, and the spread across all variants and head counts is about 1\% for
LLaMA~2 and 4\% for Falcon, against $+32\%$ and $+24\%$ when both layer types are
sparsified ({\bf RQ2}). We attribute this tolerance to (1) the intrinsic
redundancy of attention heads, (2) each retained head still attending over a
history spanning the full range of the sequence, thinned to the positions at which
it was active (whereas feedforward experts cover disjoint subspaces), and (3)
attention's higher natural reuse (Appendix~\ref{sec:perlayer}).

Despite the small perplexity penalty, the data movement savings are comparable to
the combined case: at $H = 64$, CMoE-I and CMoE-T reach $4.40$--$4.55\times$ at
50\% sparsity and $4.60$--$4.77\times$ at 75\% (over attention layers only;
Table~\ref{tab:attn-speedup}). Attention layers thus offer a particularly
favourable efficiency--quality trade-off ({\bf RQ2}).

\subsection{CMoE Applied to Feedforward Layers Only}
\label{sec:eval:ff}

\begin{figure}[h]
    \centering
    \begin{minipage}[t]{0.46\linewidth}
        \includegraphics[width=\linewidth]{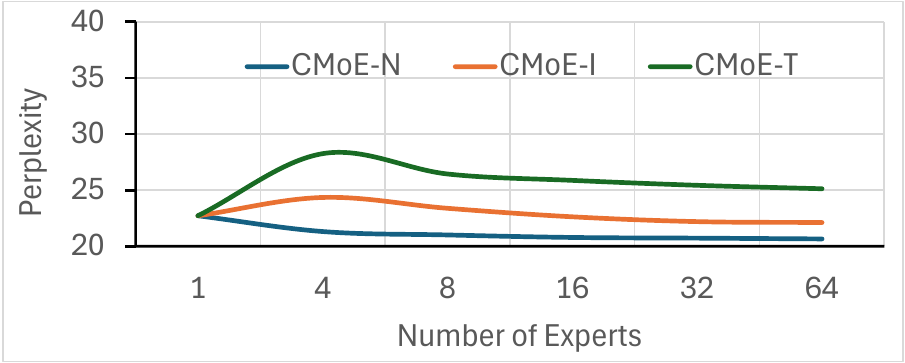}
        \centerline{(a) LLaMA~2 1B, 50\% sparsity.}
    \end{minipage}
\hfill
    \begin{minipage}[t]{0.46\linewidth}
        \includegraphics[width=\linewidth]{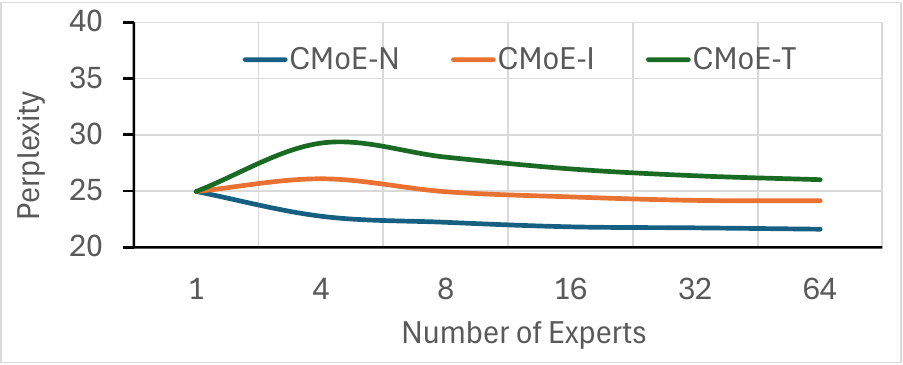}
        \centerline{(b) Falcon 1B, 50\% sparsity.}
    \end{minipage}
    \\[0.3em]
    \begin{minipage}[t]{0.46\linewidth}
        \includegraphics[width=\linewidth]{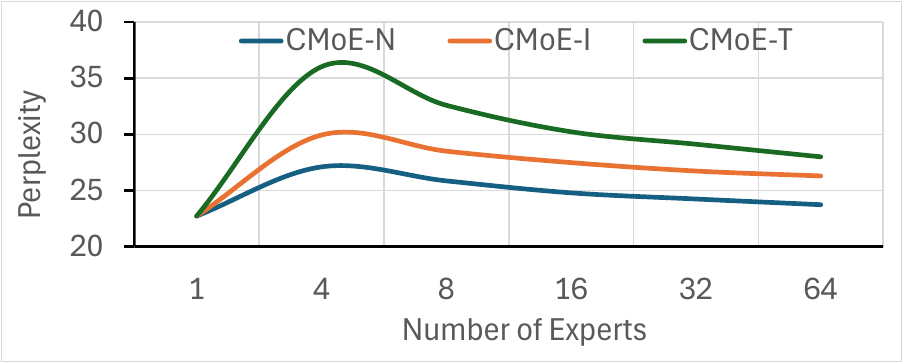}
        \centerline{(c) LLaMA~2 1B, 75\% sparsity.}
    \end{minipage}
    \hfill
    \begin{minipage}[t]{0.46\linewidth}
        \includegraphics[width=\linewidth]{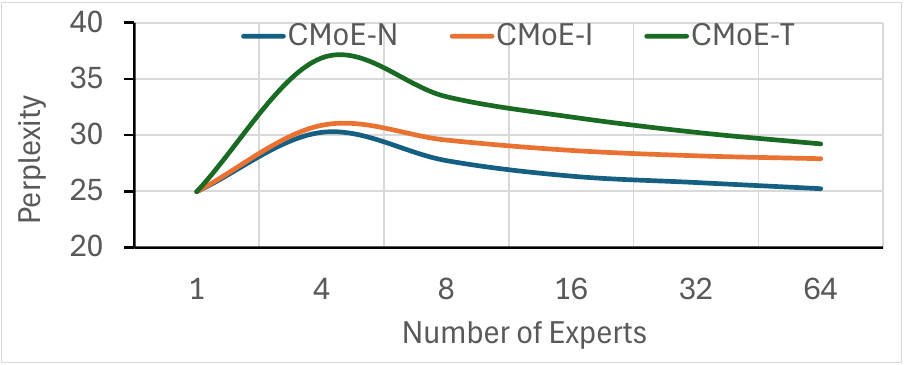}
        \centerline{(d) Falcon 1B, 75\% sparsity.}
    \end{minipage}
    \vspace*{-0.05in}
    \caption{Perplexity vs.\ $E$ for CMoE applied to feedforward layers only.}
    \label{fig:ff}
\end{figure}

Figure~\ref{fig:ff} shows the perplexity of the
model variants when CMoE is applied to the feedforward layer in isolation. The
earlier trends recur, but feedforward layers are significantly more sensitive to
CMoE sparsification than attention layers ({\bf RQ2}). For example, the spread
in perplexity across all reuse variants is approximately 37\%, considerably
larger than that observed for attention layers (Section~\ref{sec:eval:attn}),
and more in line with that observed for the combined layers
(Section~\ref{sec:eval:combined}). Thus, the qualitative perplexity trends of CMoE
applied to both layer types appear to be dictated by the feedforward layers.

The feedforward compute and data movement savings are in line with the
attention-only and combined cases. For example, for LLaMA~2 at $E = 32$, data
movement speedups (computed over feedforward layers only, not the full model)
are 3.46 at 50\% sparsity and 4.46 at 75\% sparsity. Unlike the attention layer,
these savings come at a substantially larger perplexity
cost, identifying the feedforward layer as the dominant contributor to CMoE's
quality--efficiency trade-off ({\bf RQ2}). Complete per-layer speedups are
reported in the Supplementary Material (Table~\ref{tab:ff-speedup},
Appendix~\ref{sec:perlayer}).

\subsection{Sparsity--Perplexity Trade-off}
\label{sec:eval:tradeoff}

The differing tolerance of attention and feedforward layers suggests sparsifying
them non-uniformly to reduce the perplexity penalty at high overall sparsity.
We demonstrate this with two example approaches:
Non-Uniform (NU), which applies higher sparsity to attention than feedforward
layers, and Layer Subset (LS), which sparsifies only a subset of layers.

Table~\ref{tab:tradeoff1} reports both approaches for CMoE-I on LLaMA~2 with $E=32$. NU
sparsifies attention layers at 78\% and feedforward at 50\%; LS sparsifies all
layers at 75\% except the first and last, which are left dense. Effective sparsity
is the parameter-weighted average of per-layer sparsities. 
Mono's perplexity is 22.71 for reference.

NU with $E = 32$ achieves a $3.96\times$ data movement speedup---exceeding uniform
50\% at $E = 32$ ($3.77\times$) and matching it at $E = 64$---with a higher compute
speedup ($2.79\times$ vs.\ $2.00\times$), at a cost of 1.77 perplexity points (an
8\% increase over uniform 50\%). LS achieves $2.91\times$ compute speedup at a
3.42-point perplexity increase, illustrating the benefit of shielding more
sensitive layers. These results confirm that non-uniform sparsity assignments
achieve a more favourable perplexity--efficiency trade-off than uniform
configurations ({\bf RQ4}).

\begin{table}[h]
    \centering
    \caption{Non-uniform sparsity configurations for LLaMA~2 with CMoE-I.}
    \label{tab:tradeoff1}
        \setlength{\tabcolsep}{3pt}
    \begin{tabular}{lcccccc}
        \toprule
        \multirow{2}{*}{\textbf{Approach}} & \textbf{Attn} & \textbf{FF}
            & \textbf{Effective} & \multirow{2}{*}{\textbf{Perplexity}}
            & \textbf{Data Movement} & \textbf{Compute} \\
            & \textbf{Sparsity}  & \textbf{Sparsity}    & \textbf{Sparsity}
            &                    & \textbf{speedup}     & \textbf{speedup} \\
        \midrule
        Uniform & 50\%    & 50\%        & 50.0\% & 22.86 & 3.77$\times$ & 2.00$\times$ \\
        Uniform & 75\%    & 75\%        & 75.0\% & 28.26 & 4.54$\times$ & 4.00$\times$ \\
        \midrule
        NU      & 78\%    & 50\%        & 57.0\% & 24.63 & 3.96$\times$ & 2.79$\times$ \\
        LS      & 0\%,75\%& 75\%,0\%    & 65.6\% & 26.28 & 3.20$\times$ & 2.91$\times$ \\
        \bottomrule
    \end{tabular}

\vspace*{0.2in}
\end{table}

\subsection{Model Size Scaling}
\label{sec:eval:scaling}

\textcolor{black}{To assess whether the observed trends for 1B models hold as model capacity
increases, we evaluate CMoE-I across model sizes ranging from 250M to 13B
parameters, using the combined attention and feedforward configuration at 50\%
sparsity and the 250M-token budget.} \textcolor{black}{We set the feedforward
bias to $\alpha = 0.2$ for models up to 1B, and reduce it to the tuned value
from our ablation study ($\alpha = 0.05$, or $0.07$ for LLaMA~2 7B) for the 3B
and larger models, since a larger bias over-penalises perplexity at scale for
little gain.}

Table~\ref{tab:scaling} shows that the key 1B trends---meaningful data movement
savings from logit-bias reuse at modest perplexity cost---generalise across scales
({\bf RQ5}). \textcolor{black}{Rather than compare perplexity across model sizes, which are
increasingly undertrained at the fixed budget, the table shows that CMoE's
perplexity cost stays small across scales, rising slightly for the largest models.} More training narrows this cost: doubling the budget for LLaMA~2 3B
(at $\alpha = 0.2$) reduces the penalty from 4.6\% to 3.8\%
(Appendix~\ref{sec:budget}), so the reported penalties are conservative. Data movement
savings remain strong: $3.2$--$4.0\times$ for LLaMA~2 and $2.8$--$3.6\times$ for
Falcon.

\begin{table}[h]
    \centering
    \caption{Perplexity increase over Mono and data movement speedups for CMoE-I
             at 50\% sparsity and $E = 32$ across model sizes.}
    \label{tab:scaling}
        \setlength{\tabcolsep}{4pt}
    \begin{tabular}{lcccc}
        \toprule
        & \multicolumn{2}{c}{\textbf{LLaMA~2}} & \multicolumn{2}{c}{\textbf{Falcon}} \\
        \cmidrule(lr){2-3} \cmidrule(lr){4-5}
        \textbf{Model} & \textbf{Perplexity} & \textbf{Data Movement}
                       & \textbf{Perplexity} & \textbf{Data Movement} \\
        \textbf{Size} & \textbf{Increase} & \textbf{Speedup} & \textbf{Increase}
                      & \textbf{Speedup} \\
        \cmidrule(lr){2-3} \cmidrule(lr){4-5}
        250M & $+3.0\%$ & $3.19\times$ & $+2.4\%$ & $2.77\times$ \\
        500M & $+2.2\%$ & $3.42\times$ & $+1.8\%$ & $3.08\times$ \\
        1B   & $+0.7\%$ & $3.77\times$ & $-0.1\%$ & $3.50\times$ \\
        3B   & $+1.2\%$ & $3.58\times$ & $+1.0\%$ & $3.59\times$ \\
        7B   & $+2.4\%$ & $3.97\times$ & $+2.3\%$ & $3.63\times$ \\
        13B  & $+4.0\%$ & $3.97\times$ & $+3.7\%$ & $3.63\times$ \\
        \bottomrule
    \end{tabular}

\end{table}

\subsection{End-to-End Performance}
\label{sec:eval:timing}

\begin{figure}[h]
    \centering
    \begin{minipage}[t]{0.46\linewidth}
        \includegraphics[width=\linewidth]{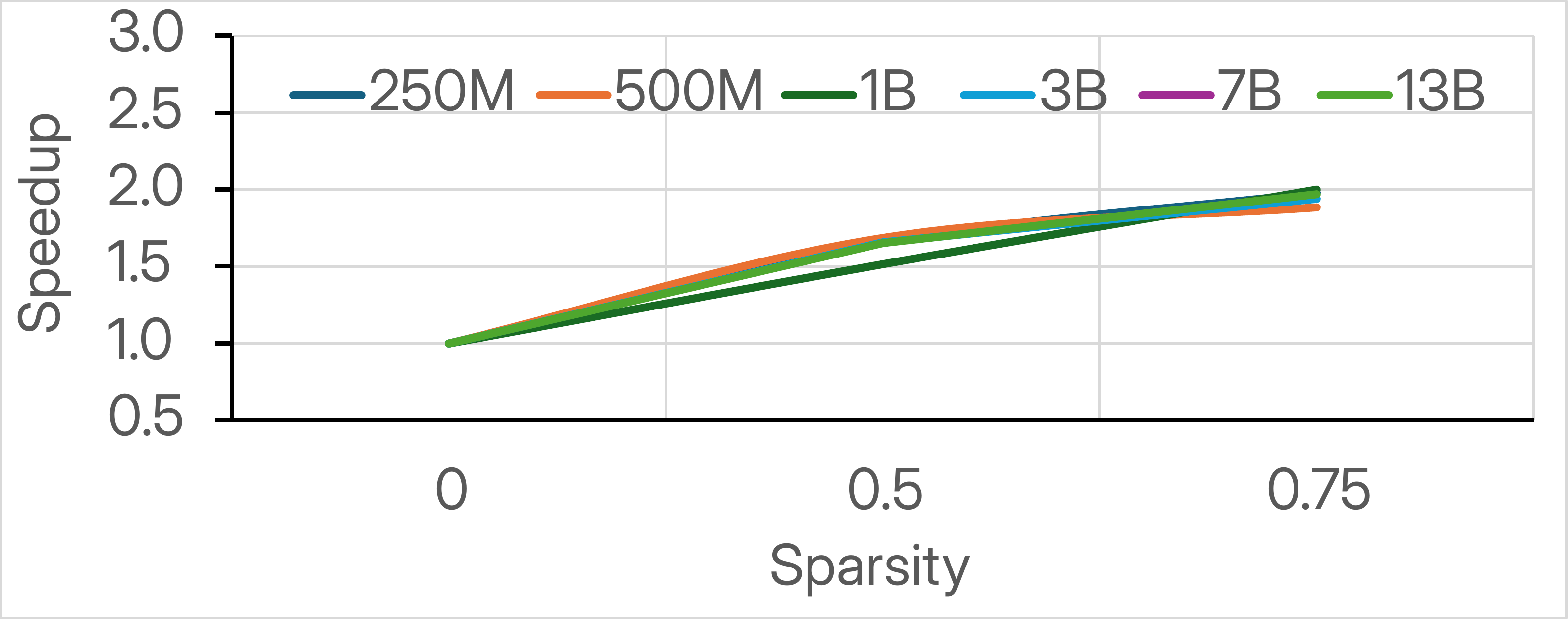}
        \centerline{(a) CMoE-I, LLaMA~2.}
    \end{minipage}
\hfill
    \begin{minipage}[t]{0.46\linewidth}
        \includegraphics[width=\linewidth]{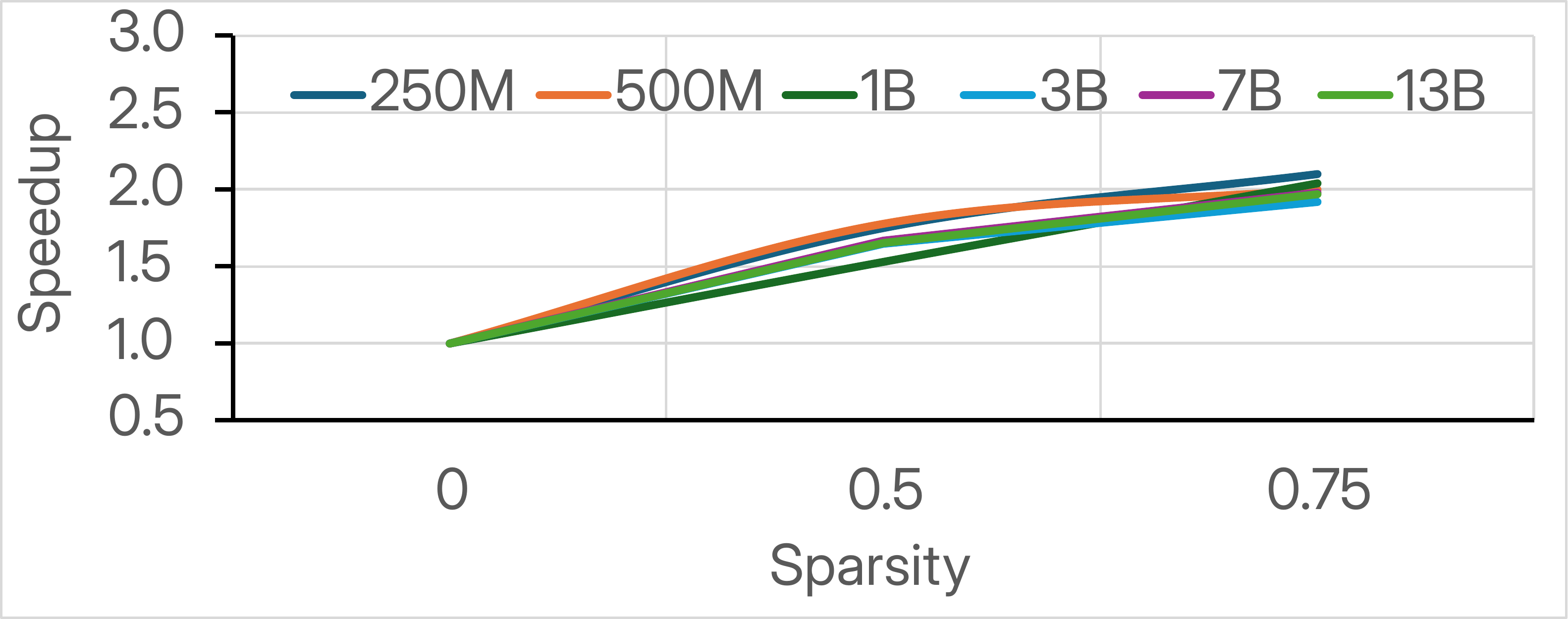}
        \centerline{(b) CMoE-I, Falcon.}
    \end{minipage}
    \caption{End-to-end speedup per decoding step for LLaMA~2 and Falcon
             ($E = 64$ at 1B and $E = 32$ at other sizes).}
    \label{fig:time}
\end{figure}

The savings reported above are theoretical upper bounds derived from router
traces. Direct measurement on a target multi-accelerator platform would be more
informative, but none is available to us. We therefore evaluate end-to-end
inference on a server with 4$\times$ NVIDIA A100 GPUs
(Appendix~\ref{sec:hardware}) as a \emph{proof of concept}. This server lacks
the target's characteristics: layers are placed on GPUs automatically rather than
by explicit placement of experts and data, and hardware-managed caches give no
guarantee that a reused expert stays resident. \textcolor{black}{The aim is to establish that
CMoE's savings are realisable as wall-clock speedups, not to measure what a target
platform would deliver or to characterise throughput or latency.}

Figure~\ref{fig:time} shows the speedup over Mono in time per autoregressive
decoding step (batch size 1, 4096-token context, mean of 50 timed iterations)
for CMoE-I applied to both layer types. Speedup grows with sparsity but
sub-linearly: 1.5--1.8$\times$ at 50\% (versus 2$\times$ theoretical) and
1.9--2.1$\times$ at 75\% (versus 4$\times$). A single decoding step reflects the
sparsity of the routed sublayers rather than reuse across tokens, which is what
distinguishes CMoE-I from CMoE-N, so we report CMoE-I only. The attention and
feedforward sublayers fall by nearly the same factor as the full step (e.g.,
1.52$\times$ and 1.56$\times$ versus 1.52$\times$ for LLaMA~2 1B at 50\%), so the
shortfall lies inside the sparsified path. We attribute it to routing and dispatch
work that does not diminish with sparsity, run here as general-purpose CUDA
kernels, and to the GPU's lack of any guarantee that skipping an expert avoids
moving its weights; neither holds on a platform with explicitly managed local
memory. Nonetheless, CMoE delivers consistent speedups across all evaluated
models ({\bf RQ3}).



\section{Related Work}
\label{sec:discuss}

Approaches to efficient LLM inference include quantisation, which reduces the
bit-width of weight representations~\citep{frantar23gptq}; weight sparsification,
which removes parameters~\citep{frantar23sparsegpt, sun24wanda}; and activation sparsity, which dynamically skips computation
per input~\citep{li23lazyneuron, liu23dejavu}.
\textcolor{black}{CMoE is largely orthogonal to quantisation, so we focus on sparsification.}

Among weight-pruning methods, SparseGPT~\citep{frantar23sparsegpt} and
Wanda~\citep{sun24wanda} impose unstructured and \emph{N:M} semi-structured
sparsity post-training, and \citet{mishra21sparse} target \emph{N:M} sparsity for
GPU Sparse Tensor Cores. Activation-sparsity methods instead leave weights intact
and skip computation dynamically~\citep{li23lazyneuron, liu23dejavu,
mirzadeh24relu, jaszczur21sparse}, including \citet{zhang22moefication}, which
recasts dense feedforward layers as implicit mixtures of experts. \textcolor{black}{CMoE shares this
input dependence, but rather than individual neurons, which yield many small,
irregular transfers, it selects coarse-grained weight \emph{blocks} that move as
large contiguous transfers.}

\textcolor{black}{The above approaches all impose unstructured or semi-structured sparsity, whose
irregular access patterns are difficult to exploit on multi-accelerator platforms
and demand specialised kernels and packing formats~\citep{cetin26sparser}, so a
performance comparison against them on such platforms would not be meaningful.
CMoE instead adopts a sparsity \emph{structure} matched to the platform's
data-movement patterns: each expert is a contiguous column block that maps to a
single accelerator and moves via high speed transfers (e.g., DMA) of
multi-accelerator arrays. It also differs from fine-grained MoE
designs~\citep{dai24deepseekmoe, he24million}, which, as in standard MoE, add
parameters beyond those of a dense model, and use many small experts (down to
single neurons in \citet{he24million}), producing many small, irregular transfers.}

SwitchHead~\citep{csordas23switchhead} routes each head's value and output
projections among experts. Most directly related, Mixture of Heads Attention
(MoH)~\citep{jin24moh} treats attention heads as experts and routes each token to
a subset---matching dense multi-head attention while using only 50--90\% of
heads---whereas Mixture of Block Attention~\citep{lu25moba} routes
across sequence blocks rather than heads. CMoE applies the same head-as-expert
insight but additionally introduces logit biasing to induce head reuse across
consecutive tokens, reducing data movement in multi-accelerator inference.

CMoE's reuse mechanism shares its interface, a term added to the router logits
before top-$k$ selection, with the load-balancing bias of
\citet{wang24loadbalance}, which counters the tendency of routers to collapse onto
a few favoured experts. Logit biasing as a concept is general, and
we make no claim to it. The formulation differs: rather than a per-expert bias
adjusted during training according to expert load, CMoE adds a fixed scalar to the logits of the preceding
token's active set, so the bias depends on routing history and can be applied to
an already-trained model. The application is also new: to the best of our knowledge, logit
biasing has not been used to induce temporal locality in expert selection, an
objective opposite to load balancing. \textcolor{black}{The KV cache~\citep{pope23efficiently}
provides complementary activation reuse (Section~\ref{sec:cmoe:kv}).}

\section{Concluding Remarks}
\label{sec:conc}

\textcolor{black}{We proposed CMoE, a column-wise Mixture-of-Experts formulation that introduces
{\em logical} structured sparsity into LLM feedforward and attention layers,
yielding compute and data movement savings on accelerator
arrays proportional to the sparsity level.} Its logit-bias reuse technique further
increases data movement savings by encouraging the router to repeat expert
selections across consecutive tokens. On LLaMA~2 and Falcon at 50\%
sparsity, CMoE---particularly with inference-time bias---preserves model quality
within a 10\% perplexity threshold of the dense baseline while achieving these
reductions. \textcolor{black}{Attention layers prove far more tolerant to sparsification
than feedforward layers, enabling non-uniform trade-offs.}

\textcolor{black}{Future directions include combining CMoE with quantisation, evaluating it on
multi-accelerator hardware with larger models and datasets, pairing it with an
auxiliary load-balancing loss to recover the training-time variant's perplexity
gap, tuning per-layer sparsity through design-space exploration, and applying it
to reasoning models.}

\acks{This work is supported by a research grant from Fujitsu Limited, Japan.
We thank Denvr AI for their generous support in cloud compute credits, which
made this work possible.}

\bibliography{refs}

\newpage
\centerline{\Large \bf CMoE: Coarse-Grained Structured Sparsity in\vspace*{0.25em}}
\centerline{\Large \bf  LLMs for Efficient Compute and Data Movement}
~\\
\centerline{\large \bf Supplementary Material}
~\\

\appendix
\section{Hardware and Training Details}
\label{sec:hardware}


\textcolor{black}{All experiments in this work were conducted on instances hosted by Denvr AI
Cloud~\citep{denvr}.} Each instance has the following hardware configuration:

\begin{itemize}
    \item \textbf{CPU:} 52 vCPUs; Host CPU AMD EPYC 7003 (``Milan''), with per-core L1
    instruction and data caches of 32~kB, per-core L2 cache of 512~kB, and
    L3 cache of 32~MB per CCX (256~MB total).
    \item \textbf{RAM:} 460~GB system memory.
    \item \textbf{GPUs:} 4$\times$ NVIDIA A100 40~GB (PCIe).
\end{itemize}

The software environment comprised CUDA 12.4, PyTorch 2.6, and Python 3.13.
Training experiments were parallelised across 4 instances simultaneously,
with each instance handling an independent configuration. For the primary
experimental configuration used in this work (LLaMA~2 or Falcon 1B with
250M training tokens), a single training run requires approximately 10~hours
per data point on average.
%
%
End-to-end inference timing experiments (Section~\ref{sec:eval:timing}) were
conducted on a single instance.

\section{Dataset Details}
\label{sec:datasets}

All models are trained on a subset of the C4 dataset~\citep{raffel20t5}, a large
corpus of filtered web text derived from Common Crawl. We use the set
as provided by the Hugging Face Datasets library~\citep{lhoest21datasets}. The training
subset consists of the first 250M tokens from the dataset, taken in order from
the beginning of the training split that is shuffled using a fixed seed. No
additional filtering or resampling is applied.

Tokenisation follows the standard procedure for each model architecture: we
use the LLaMA~2 tokeniser~\citep{touvron23llama2} for LLaMA~2 experiments and the Falcon
tokeniser~\citep{almazrouei23falcon} for Falcon experiments.

For evaluation, perplexity is computed on the C4 validation split. The same
tokeniser settings are used for evaluation as for training.

\section{Per-Layer Results}
\label{sec:perlayer}

\paragraph{Why attention tolerates sparsification.}
We attribute the attention layer's tolerance to three properties of the attention
mechanism. First, attention heads exhibit more intrinsic redundancy than
feedforward column blocks, as shown by prior work~\citep{michel19sixteen,
voita19heads}; CMoE routing exploits this redundancy by selecting only the most
relevant heads per token. Second, each active head still attends over a history
spanning the full range of the sequence, thinned to the positions at which the head
was active (Section~\ref{sec:cmoe:kv}), whereas feedforward experts cover disjoint subsets of the hidden
dimension. Thus, deactivating feedforward experts strictly narrows the
representational subspace available to the layer. Third, attention layers
exhibit markedly higher \emph{natural} reuse than the feedforward layer
(Appendix~\ref{sec:ablation:natural}; e.g., CMoE-N reaches $2.87\times$ vs.\
$2.51\times$ data movement at $E=32$, 50\% sparsity). We interpret this as an
independent realisation of the same redundancy in that a small, stable subset
of heads carries most of the computation, so the router spontaneously re-selects
it across consecutive tokens. The logit bias then reinforces a tendency the layer
already exhibits rather than imposing a new one, consistent with the smaller
perplexity penalty attention incurs under biasing.

\paragraph{Data movement reduction for attention layers.} 
~\\
\begin{table}[h!]
    \centering
    \caption{Theoretical data movement reduction for CMoE
    applied to the attention layer only.}
    \label{tab:attn-speedup}
        \setlength{\tabcolsep}{3pt}
    \resizebox{\textwidth}{!}{%
    \begin{tabular}{lcccc|cccc|cccc}
        \toprule
        & \multicolumn{4}{c|}{\textbf{Natural (CMoE-N)}}
        & \multicolumn{4}{c|}{\textbf{Inference-Time (CMoE-I)}}
        & \multicolumn{4}{c}{\textbf{Training-Time (CMoE-T)}} \\
        \cmidrule(lr){2-5} \cmidrule(lr){6-9} \cmidrule(lr){10-13}
        & \multicolumn{2}{c}{\textbf{LLaMA~2}} & \multicolumn{2}{c|}{\textbf{Falcon}}
        & \multicolumn{2}{c}{\textbf{LLaMA~2}} & \multicolumn{2}{c|}{\textbf{Falcon}}
        & \multicolumn{2}{c}{\textbf{LLaMA~2}} & \multicolumn{2}{c}{\textbf{Falcon}} \\
        \cmidrule(lr){2-3} \cmidrule(lr){4-5} \cmidrule(lr){6-7}
        \cmidrule(lr){8-9} \cmidrule(lr){10-11} \cmidrule(lr){12-13}
        \textbf{H}
        & \textbf{50\%} & \textbf{75\%} & \textbf{50\%} & \textbf{75\%}
        & \textbf{50\%} & \textbf{75\%} & \textbf{50\%} & \textbf{75\%}
        & \textbf{50\%} & \textbf{75\%} & \textbf{50\%} & \textbf{75\%} \\
        \midrule
        4  & 2.22 & 4.06 & 2.22 & 4.06 & 2.40 & 4.10 & 2.40 & 4.10 & 2.44 & 4.14 & 2.47 & 4.14 \\
        8  & 2.30 & 4.12 & 2.52 & 4.12 & 2.55 & 4.20 & 3.05 & 4.20 & 2.85 & 4.28 & 2.95 & 4.32 \\
        16 & 2.73 & 4.23 & 2.58 & 4.17 & 3.60 & 4.40 & 3.20 & 4.30 & 3.52 & 4.53 & 3.28 & 4.47 \\
        32 & 2.87 & 4.29 & 2.78 & 4.23 & 4.05 & 4.50 & 3.75 & 4.40 & 4.22 & 4.67 & 3.86 & 4.57 \\
        64 & 2.97 & 4.34 & 2.89 & 4.34 & 4.40 & 4.60 & 4.10 & 4.60 & 4.55 & 4.77 & 4.56 & 4.73 \\
        \bottomrule
    \end{tabular}%
    }

\end{table}

\paragraph{Data movement reduction for feedforward layers.}
~\\
\begin{table}[h!]
    \centering
    \caption{Theoretical data movement reduction for CMoE applied to the
             feedforward layer only.}
    \label{tab:ff-speedup}
        \setlength{\tabcolsep}{3pt}
    \resizebox{\textwidth}{!}{%
    \begin{tabular}{lcccc|cccc|cccc}
        \toprule
        & \multicolumn{4}{c|}{\textbf{Natural (CMoE-N)}}
        & \multicolumn{4}{c|}{\textbf{Inference-Time (CMoE-I)}}
        & \multicolumn{4}{c}{\textbf{Training-Time (CMoE-T)}} \\
        \cmidrule(lr){2-5} \cmidrule(lr){6-9} \cmidrule(lr){10-13}
        & \multicolumn{2}{c}{\textbf{LLaMA~2}} & \multicolumn{2}{c|}{\textbf{Falcon}}
        & \multicolumn{2}{c}{\textbf{LLaMA~2}} & \multicolumn{2}{c|}{\textbf{Falcon}}
        & \multicolumn{2}{c}{\textbf{LLaMA~2}} & \multicolumn{2}{c}{\textbf{Falcon}} \\
        \cmidrule(lr){2-3} \cmidrule(lr){4-5} \cmidrule(lr){6-7}
        \cmidrule(lr){8-9} \cmidrule(lr){10-11} \cmidrule(lr){12-13}
        \textbf{E}
        & \textbf{50\%} & \textbf{75\%} & \textbf{50\%} & \textbf{75\%}
        & \textbf{50\%} & \textbf{75\%} & \textbf{50\%} & \textbf{75\%}
        & \textbf{50\%} & \textbf{75\%} & \textbf{50\%} & \textbf{75\%} \\
        \midrule
        4  & 2.21 & 4.00 & 2.15 & 4.04 & 2.50 & 4.00 & 2.35 & 4.08 & 3.08 & 4.20 & 2.76 & 4.28 \\
        8  & 2.27 & 4.11 & 2.23 & 4.11 & 2.65 & 4.23 & 2.54 & 4.23 & 3.58 & 4.52 & 3.10 & 4.64 \\
        16 & 2.36 & 4.14 & 2.32 & 4.18 & 2.92 & 4.31 & 2.81 & 4.38 & 3.96 & 4.80 & 3.57 & 4.89 \\
        32 & 2.51 & 4.21 & 2.48 & 4.21 & 3.46 & 4.46 & 3.35 & 4.46 & 4.44 & 5.09 & 4.02 & 5.05 \\
        64 & 2.66 & 4.30 & 2.68 & 4.24 & 4.12 & 4.69 & 4.23 & 4.54 & 4.83 & 5.25 & 4.79 & 5.30 \\
        \bottomrule
    \end{tabular}%
    }

\end{table}

\section{Ablation Studies}
\label{sec:ablation}

\subsection{Logit Bias Scale}
\label{sec:ablation:bias}

The logit bias hyperparameter $\alpha$ controls the strength of the reuse
signal relative to the raw router logit distribution. Too small a value
provides insufficient incentive for the router to repeat selections, yielding
little reuse, whereas too large a value overrides the router's learned
preferences entirely, potentially degrading model quality. We swept $\alpha$
over $\{0.05, 0.10, 0.20\}$ for feedforward experiments and over
$\{0.02, 0.05, 0.10\}$ for attention experiments, selecting $\alpha = 0.2$ for
feedforward and $\alpha = 0.05$ for attention.

The upper panel  of Table~\ref{tab:alpha-sweep} reports the attention sweep over the shifted grid
$\{0.02, 0.05, 0.10\}$. In contrast to the feedforward layer, perplexity depends
only weakly on $\alpha$ and stays close to Mono across the entire grid, consistent
with the attention layer's high natural reuse and its tolerance to sparsification
(Section~\ref{sec:eval:attn}). We therefore select the small $\alpha = 0.05$,
which captures most of the available reuse at negligible quality cost; larger
values yield little additional data movement and are omitted.

The lower panel of Table~\ref{tab:alpha-sweep} reports the feedforward sweep.
Larger $\alpha$ increases data movement reuse but at a growing perplexity cost;
we select $\alpha = 0.2$ to prioritise data movement savings while keeping the
penalty bounded. The penalty is small at $\alpha = 0.05$---and at the 250M scale
even slightly improves perplexity---indicating that $\alpha$ benefits from tuning
and that a gentle bias is close to free.

\begin{table}[h]
    \centering
    \caption{Logit-bias $\alpha$ sweep (CMoE-I, $E = H = 32$, 50\% sparsity, 250M
    training tokens), reporting perplexity increase over Mono ($\Delta$PPL) and
    data movement speedup (DM). The attention sweep (upper panel) sparsifies the
    attention layer in isolation, to isolate its sensitivity to $\alpha$; the
    feedforward sweep (lower panel) uses the full combined configuration of the
    scaling study. The two layers are swept over different $\alpha$ grids (see
    text).}
    \label{tab:alpha-sweep}
        \setlength{\tabcolsep}{6pt}
    \begin{tabular}{lcccc}
        \toprule
        & \multicolumn{2}{c}{\textbf{LLaMA~2 250M}} & \multicolumn{2}{c}{\textbf{LLaMA~2 3B}} \\
        \cmidrule(lr){2-3} \cmidrule(lr){4-5}
        \textbf{$\alpha$} & \textbf{$\Delta$PPL} & \textbf{DM} & \textbf{$\Delta$PPL} & \textbf{DM} \\
        \midrule
        \multicolumn{5}{l}{\textit{Attention}} \\
        \midrule
        0.02 & $-0.3\%$ & $3.08\times$ & $+0.3\%$ & $3.54\times$ \\
        0.05 & $+0.1\%$ & $3.37\times$ & $+0.7\%$ & $3.98\times$ \\
        0.10 & $+0.7\%$ & $3.71\times$ & $+1.4\%$ & $4.18\times$ \\
        \midrule
        \multicolumn{5}{l}{\textit{Feedforward}} \\
        \midrule
        0.05 & $-1.7\%$ & $2.87\times$ & $+1.2\%$ & $3.58\times$ \\
        0.10 & $+2.5\%$ & $3.04\times$ & $+2.5\%$ & $3.80\times$ \\
        0.20 & $+3.0\%$ & $3.20\times$ & $+4.6\%$ & $3.96\times$ \\
        \bottomrule
    \end{tabular}

\end{table}

\subsection{Natural vs.\ Induced Reuse}
\label{sec:ablation:natural}

The data movement speedups in Section~\ref{sec:eval:combined} report CMoE-N,
CMoE-I and CMoE-T on a common basis, relative to Mono, which reloads all
weights for every token. Even without any logit bias, consecutive selections of
the trained router overlap to some degree, which we term \emph{natural} reuse.
Here we characterise this natural reuse of CMoE-N and contrast it with the
induced reuse of CMoE-I and CMoE-T.

We quantify reuse by the average overlap rate $r$: the fraction of the $k$
experts active at token $t$ that were also active at token $t-1$, averaged over
the C4 validation split. The data movement speedup follows as
$\nicefrac{E}{k} \cdot \nicefrac{1}{(1 - r)}$, so $r = 0$ recovers the pure
sparsity factor and larger $r$ yields larger speedups. The overlap is measured
separately for feedforward and attention layers, since the two may differ in
their natural temporal stability.

For the primary LLaMA~2 configuration ($E = 32$, 50\% sparsity), the measured
natural overlap rate is approximately 20\% for feedforward layers and 30\% for
attention layers, rising to approximately 42\% (feedforward) and 51\% (attention)
once the logit bias is applied (CMoE-I), a factor of $2.1\times$ for
feedforward layers and $1.7\times$ for attention. Because the two measurements
differ only in whether the bias is active, this comparison isolates the
mechanism's effect directly. Attention starts from the higher natural overlap,
consistent with the greater intrinsic redundancy of attention
heads~\citep{michel19sixteen, voita19heads}.

Table~\ref{tab:reuse-natural} reports the natural-reuse data movement speedup of
CMoE-N for the combined configuration, to be read alongside the
logit-bias-induced values of CMoE-I and CMoE-T in
Table~\ref{tab:combined-speedup}. Every natural-reuse entry lies below the
corresponding CMoE-I value, confirming that the logit bias consistently adds
overlap on top of that of the unbiased router.

\begin{table}[h]
    \centering
    \caption{Natural-reuse data
    movement speedup for CMoE-N (no logit bias), combined feedforward and
    attention configuration. Compare with the induced reuse of CMoE-I/CMoE-T in
    Table~\ref{tab:combined-speedup}.}
    \label{tab:reuse-natural}
        \setlength{\tabcolsep}{3pt}
    \begin{tabular}{lcccc}
        \toprule
        & \multicolumn{2}{c}{\textbf{LLaMA~2 1B}} & \multicolumn{2}{c}{\textbf{Falcon 1B}} \\
        \cmidrule(lr){2-3} \cmidrule(lr){4-5}
        \textbf{E/H} & \textbf{50\%} & \textbf{75\%} & \textbf{50\%} & \textbf{75\%} \\
        \midrule
        4  & 2.21 & 4.04 & 2.15 & 4.04 \\
        8  & 2.36 & 4.11 & 2.31 & 4.07 \\
        16 & 2.53 & 4.18 & 2.39 & 4.14 \\
        32 & 2.58 & 4.21 & 2.52 & 4.18 \\
        64 & 2.62 & 4.24 & 2.59 & 4.21 \\
        \bottomrule
    \end{tabular}

\end{table}

Tables~\ref{tab:reuse-natural-attn} and~\ref{tab:reuse-natural-ff} report the
per-layer natural-reuse speedups for the attention-only and feedforward-only
configurations, to be read alongside the induced values of
Tables~\ref{tab:attn-speedup} and~\ref{tab:ff-speedup} respectively. Consistent
with the higher natural overlap reported above, the attention layer's CMoE-N
speedups exceed those of the feedforward layer.

\begin{table}[h]
    \centering
    \caption{Natural-reuse data
    movement speedup for CMoE-N (no logit bias), attention layer only. Compare
    with the induced reuse of CMoE-I/CMoE-T in Table~\ref{tab:attn-speedup}.}
    \label{tab:reuse-natural-attn}
        \setlength{\tabcolsep}{3pt}
    \begin{tabular}{lcccc}
        \toprule
        & \multicolumn{2}{c}{\textbf{LLaMA~2 1B}} & \multicolumn{2}{c}{\textbf{Falcon 1B}} \\
        \cmidrule(lr){2-3} \cmidrule(lr){4-5}
        \textbf{H} & \textbf{50\%} & \textbf{75\%} & \textbf{50\%} & \textbf{75\%} \\
        \midrule
        4  & 2.22 & 4.06 & 2.22 & 4.06 \\
        8  & 2.30 & 4.12 & 2.52 & 4.12 \\
        16 & 2.73 & 4.23 & 2.58 & 4.17 \\
        32 & 2.87 & 4.29 & 2.78 & 4.23 \\
        64 & 2.97 & 4.34 & 2.89 & 4.34 \\
        \bottomrule
    \end{tabular}

\end{table}

\begin{table}[h]
    \centering
    \caption{Natural-reuse data
    movement speedup for CMoE-N (no logit bias), feedforward layer only. Compare
    with the induced reuse of CMoE-I/CMoE-T in Table~\ref{tab:ff-speedup}.}
    \label{tab:reuse-natural-ff}
        \setlength{\tabcolsep}{3pt}
    \begin{tabular}{lcccc}
        \toprule
        & \multicolumn{2}{c}{\textbf{LLaMA~2 1B}} & \multicolumn{2}{c}{\textbf{Falcon 1B}} \\
        \cmidrule(lr){2-3} \cmidrule(lr){4-5}
        \textbf{E} & \textbf{50\%} & \textbf{75\%} & \textbf{50\%} & \textbf{75\%} \\
        \midrule
        4  & 2.21 & 4.00 & 2.15 & 4.04 \\
        8  & 2.27 & 4.11 & 2.23 & 4.11 \\
        16 & 2.36 & 4.14 & 2.32 & 4.18 \\
        32 & 2.51 & 4.21 & 2.48 & 4.21 \\
        64 & 2.66 & 4.30 & 2.68 & 4.24 \\
        \bottomrule
    \end{tabular}

\end{table}

\section{Training Budget and Seeds}
\label{sec:budget}

\paragraph{Training budget.}
Every model is trained on a fixed 250M-token budget regardless of size, which is
about 0.25 tokens per parameter at 1B and only about 0.02 at 13B, two and three
orders of magnitude below the compute-optimal ratio~\citep{hoffmann22chinchilla}.
A single 1B run at our budget takes approximately 10 hours
(Appendix~\ref{sec:hardware}). Compute-optimal training of a 1B model requires
roughly 20B tokens, or $80\times$ our budget, which would put a single data point
at approximately 33 days, and the sweep establishing our trade-offs comprises on
the order of 200 runs. Training below compute-optimal budgets is common practice
when the purpose is to characterise a mechanism without industry-scale
compute~\citep{khandelwal25academic, besiroglu24computedivide}, and we accordingly
scope our claims to the relative behaviour of CMoE variants, layer types, and
scales under controlled conditions.

To measure the effect of additional training directly, we trained LLaMA~2 3B under
the combined configuration of the scaling study (CMoE-I, $E = H = 32$, 50\%
sparsity, feedforward $\alpha = 0.2$) on both the standard 250M-token budget and a
doubled 500M-token budget, each against a dense baseline trained on the same
budget. Table~\ref{tab:budget} shows that both models improve and the gap between
them narrows. The CMoE perplexity penalty is therefore partly an artefact of the
budget, and the penalties reported in Section~\ref{sec:eval} are the pessimistic
end of the range.

\begin{table}[h]
    \centering
    \caption{Effect of doubling the training budget on the CMoE perplexity
    penalty, LLaMA~2 3B, combined configuration, $\alpha = 0.2$.}
    \label{tab:budget}
    \begin{tabular}{lccc}
        \toprule
        \textbf{Training budget} & \textbf{Dense} & \textbf{CMoE-I} & \textbf{Penalty} \\
        \midrule
        250M tokens & 19.75 & 20.66 & $+4.6\%$ \\
        500M tokens & 17.25 & 17.91 & $+3.8\%$ \\
        \bottomrule
    \end{tabular}
\end{table}

\paragraph{Single-seed training.}
Each configuration is trained once, with a single fixed seed, so no estimate of
run-to-run variation is available. The conclusions we draw are nonetheless
comparative and rest on patterns rather than single comparisons. The 1B combined
sweep (Figure~\ref{fig:combined}) comprises sixty configurations: five values of
$E$, two sparsity levels, three variants, and two architectures. Across these,
perplexity decreases with $E$ for every combination of architecture, sparsity
level, and variant, and CMoE-N, CMoE-I, and CMoE-T rank in that order in all twenty
groups of architecture, sparsity, and $E$, without crossing and with a minimum gap
of 3.5\%. For seed noise to produce these patterns it would have to act coherently
across the sweep, and their agreement across two architectures indicates that they
are properties of CMoE rather than of a run. Single comparisons, such as the sub-1\% differences from Mono reported in
Section~\ref{sec:eval}, should be read as indicative.

\end{document}